\documentclass[10pt,twocolumn,letterpaper]{article}

\PassOptionsToPackage{table}{xcolor}
\usepackage[pagenumbers]{cvpr}              %
\usepackage{comment}
\usepackage{pifont}

\newcommand{\method}{\textsc{SuperStream}}
\newcommand{\myparagraph}[1]{\vspace{0.5mm}\noindent\textbf{#1}}
\newcommand{\fullcloud}{Full-cloud}
\newcommand{\randomhistory}{Random-history}
\newcommand{\farthesthistory}{Farthest-history}
\newcommand{\farthestbuffer}{Farthest-buffer}
\newcommand{\randombuffer}{Random-buffer}
\usepackage{amsmath}
\usepackage{booktabs}
\usepackage{siunitx}
\usepackage{graphicx}
\usepackage{multirow}
\newlength\groupw
\usepackage{xcolor}
\definecolor{improvement}{RGB}{0,125,65}
\patchcmd{\abstract}{\vspace*{12pt}}{\vspace*{9pt}}{}{\PackageWarning{preamble}{abstract gap patch failed}}
\patchcmd{\endabstract}{\vspace*{12pt}}{}{}{\PackageWarning{preamble}{endabstract gap patch failed}}

\usepackage{booktabs,multirow,graphicx,pifont,diagbox}
\usepackage[table]{xcolor}
\definecolor{oraclefg}{gray}{0.45}
\definecolor{bestbg}{RGB}{201,184,219}
\definecolor{secondbg}{RGB}{241,236,246}

\usepackage{helvet}

\definecolor{cvprblue}{rgb}{0.21,0.49,0.74}
\usepackage[pagebackref,breaklinks,colorlinks,allcolors=cvprblue]{hyperref}

\def\confName{CVPR}
\def\confYear{2027}

\title{\textsc{SuperStream}: Incremental Superquadric Decomposition\\from Egocentric Videos}

\author{
Giacomo Cir\`o$^{1,2}$\quad
Elisabetta Fedele$^{2}$\quad
Marc Pollefeys$^{2,3}$\quad
Zuria Bauer$^{2}$\quad
Chiara Plizzari$^{1}$\\
$^{1}$Bocconi University\quad
$^{2}$ETH Zurich\quad
$^{3}$Microsoft
}

\begin{document}
\twocolumn[{
    \maketitle
    \vspace{-30pt}
    \begin{center}
        \captionsetup{type=figure}
        \includegraphics[width=\textwidth]{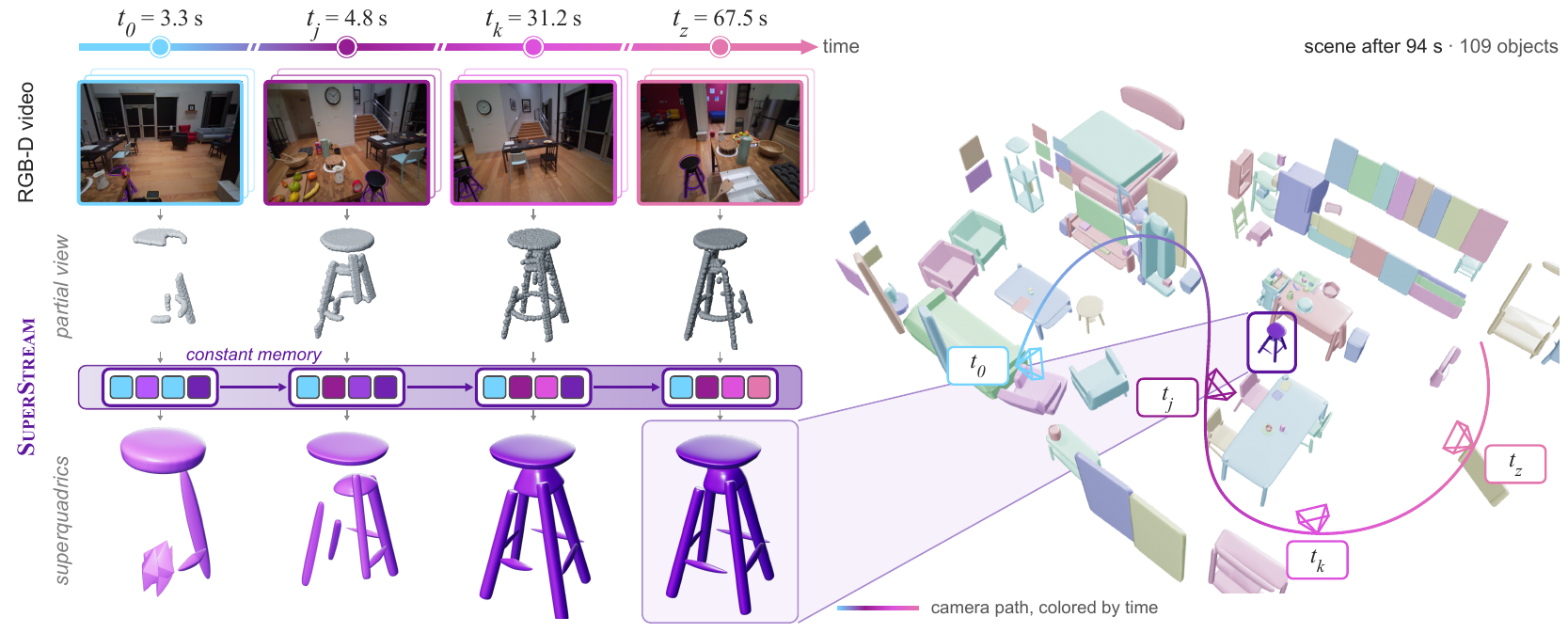}
        \vspace{-17pt}
        \caption{\textbf{\method{} incrementally decomposes objects into superquadrics from egocentric RGB-D videos.} As new frames arrive, \method{} updates its superquadric-based state to aggregate newly observed geometry (\textit{left}). Over an egocentric trajectory, this produces an object-centric superquadric decomposition of the scene (\textit{right}). Different colors denote different objects.}
        \label{fig:teaser}
    \end{center}
}]
\begin{abstract}
Reconstructing a scene from egocentric video requires building a coherent 3D representation from a stream of partial views. As the camera moves, newly revealed geometry must be integrated while information about regions that leave the field of view is retained. Superquadric primitives offer a compact representation of objects, but existing decomposition methods have been developed on synthetic data and to reconstruct input point clouds in a single forward pass, without accumulating information across frames. We introduce \method{}, the first method for incremental superquadric reconstruction from real egocentric RGB-D video. \method{} learns to aggregate partial views into a compact latent superquadric state, recovering object geometry without storing or revisiting past inputs, keeping memory constant over the sequence. Experiments show that \method{} preserves geometry and, relative to a full-cloud oracle, keeps improving as coverage increases, while baselines plateau or deteriorate. It achieves higher IoU with both ground-truth and estimated cameras and masks.

\noindent Project page: {\small\url{https://superstream3d.github.io}}
\vspace*{\fill}
\end{abstract}

\section{Introduction}
\label{sec:intro}
Egocentric video reveals a scene incrementally: each frame captures only part of the surrounding geometry, and objects repeatedly enter and leave the field of view. Wearable devices such as Project Aria~\cite{engel2023project} and large-scale egocentric datasets~\cite{grauman2022ego4d,pan2023aria} make reconstructing scenes from such streams increasingly relevant. %

Existing reconstruction methods typically maintain dense geometric representations, such as fused point clouds or volumetric maps~\cite{newcombe2011kinectfusion}, or representations designed for photorealistic rendering, such as radiance fields~\cite{mildenhall2021nerf} and 3D Gaussians~\cite{kerbl20233d}. While detailed, these representations become costly to store and process as the scene grows, and they do not organize geometry into objects and parts.

More expressive geometric primitives offer an alternative, allowing complex geometry to be approximated with fewer elements while providing compact, structured representations that support spatial reasoning and interaction. Among these, superquadrics~\cite{barr1981superquadrics} offer a favorable trade-off between expressivity and compactness, representing cuboids, ellipsoids, cylinders, and intermediate shapes through a small set of continuous parameters. Previous work has demonstrated their potential for compact and structured 3D reconstruction~\cite{tulsiani2017learning,tu2025superq,fedele2025superdec,fedele2026spacecontrol,tavernini2026superflex}.
However, these methods treat each point cloud as an independent reconstruction problem, without maintaining a persistent representation across views. For embodied interaction, an object representation must be available and updated as new observations arrive and new geometry is revealed, while retaining information about parts no longer visible.

We address this limitation with \method{}, the first method for incremental superquadric reconstruction from real egocentric RGB-D video. For each object, \method{} represents accumulated geometry with a compact, fixed-size set of latent superquadric tokens. A learned recurrent aggregator integrates each incoming partial point cloud while preserving previously observed structure. The tokens can be decoded into a superquadric decomposition at any step, and observations are discarded after processing, keeping memory constant with respect to sequence length.

We evaluate \method{} on three datasets of sequential object observations: synthetic orbital renders from ShapeNet~\cite{chang2015shapenet}, synthetic egocentric videos from Aria Synthetic Environments (ASE)~\cite{avetisyan2024scenescript}, and real egocentric video from Aria Digital Twin (ADT)~\cite{pan2023aria}. Relative to a full-cloud oracle, \method{} improves as surface coverage increases, whereas baselines plateau or deteriorate. Qualitative results show consistent object structure across changing views, while its compact state reduces memory and computational costs compared with streaming baselines. 

Our contributions are:%

\begin{itemize}
    \item \textbf{Superquadrics as \textit{updatable} scene representation.} We formulate superquadrics as a persistent 3D memory, enabling compact and interpretable reconstruction from streaming observations.

    \item \textbf{Recurrent superquadric aggregation.} We introduce \method{}, which integrates partial observations into a fixed-size set of primitive-aligned latent tokens through channel-wise gated updates, incorporating new geometry while preserving previously observed structure without storing past inputs.

   \item \textbf{Evaluation on synthetic and real egocentric data.} We demonstrate sustained improvements with increasing coverage, higher final IoU than aggregation baselines under estimated poses and masks, and approximately 82\% lower memory use on real video.
\end{itemize}

\section{Related work}
\label{sec:related_work}

\myparagraph{Incremental and online 3D reconstruction.} Online reconstruction methods fuse sequences of depth or RGB-D frames into persistent 3D maps as observations arrive. Classical approaches maintain dense volumetric or point-based representations updated frame by frame~\cite{newcombe2011kinectfusion}, while recent neural methods use implicit functions or 3D Gaussians optimized online, such as NICE-SLAM~\cite{zhu2022nice}, Point-SLAM~\cite{sandstrom2023point}, and Gaussian-splatting-based SLAM~\cite{matsuki2024gaussian}. Closer to our egocentric setting, Yuan et al.~\cite{yuan2025self} reconstruct dense 4D scene geometry from monocular egocentric video. However, these methods primarily maintain dense or spatially distributed representations, without explicitly decomposing objects into compact, interpretable geometric primitives. In contrast, we maintain a fixed-size, object-centric state without storing or revisiting past observations.

\myparagraph{Recurrent aggregation across observations.} Closer to our formulation, recurrent methods maintain a fixed-size latent state that is progressively updated with new observations. Choy et al.~\cite{choy20163d} use an LSTM-based network to aggregate multiple images into a latent state decoded into voxel occupancy, showing that recurrent aggregation can be learned by supervising only the final reconstruction against the complete shape. More recently, CUT3R~\cite{cut3r} introduces a recurrent transformer that maintains a persistent scene state, enabling online 3D reconstruction by predicting dense pointmaps from incoming images. We follow the same principle of recurrent state updates, but maintain a fixed-size set of latent tokens directly associated with superquadric primitives. This lets us decode an explicit 3D decomposition at every step, with constant memory footprint.

\begin{figure*}[!t]
    \centering
    \includegraphics[width=\linewidth]{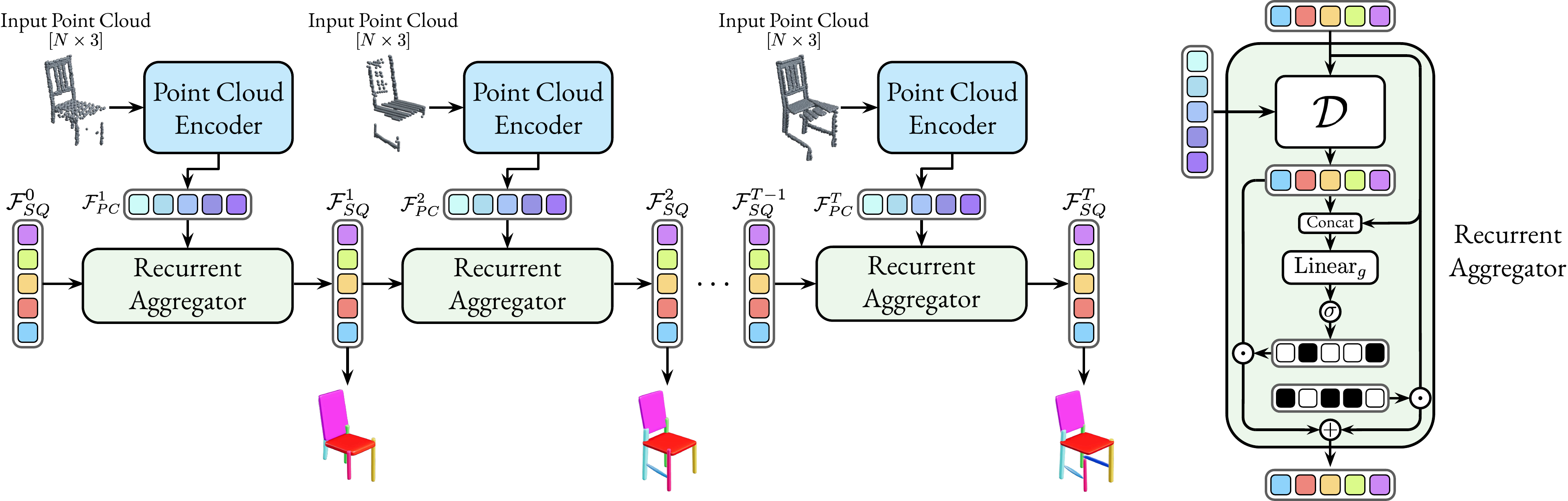}
    \vspace{-13.9pt}
    \caption{\textbf{\method{} overview.} Each incoming RGB-D frame provides partial object point clouds, which are encoded into point features. For each object, the recurrent aggregator $\mathcal{R}$ integrates these features into a persistent superquadric state, decoded into an updated reconstruction at every step. \textbf{Right:} the decoder $\mathcal{D}$ refines the previous state using the incoming features, and a learned channel-wise gate combines the previous and refined states. Only the fixed-size state is carried forward; past point clouds are discarded, keeping memory constant with respect to sequence length.}
    \vspace{-15pt}
    \label{fig:method}
\end{figure*}

\myparagraph{Superquadric-based point cloud decomposition.} Superquadrics~\cite{barr1981superquadrics} offer a favorable trade-off between expressivity and compactness, enabling downstream applications such as physical reasoning~\cite{tu2025superq}, collision checking~\cite{fedele2025superdec}, and editing~\cite{fedele2026spacecontrol,sella2026prox}. Traditional methods~\cite{solina1990recovery,jaklic2000segmentation,liu2022robust,liu2023marching,wang2025light} rely on optimization to fit superquadrics to point clouds, but are computationally expensive and prone to local minima, motivating unsupervised learning-based methods. Paschalidou et al.~\cite{paschalidou2019superquadrics} learn to decompose objects from specific categories by balancing reconstruction accuracy and primitive compactness. SuperDec~\cite{fedele2025superdec} extends this to a category-agnostic setting, introducing a feed-forward architecture that improves reconstruction accuracy. SuperFlex~\cite{tavernini2026superflex} further improves reconstruction through deformable primitives, an improved loss, and robustness to partial observations. However, all these methods operate in a \textit{single-pass} setting, without the ability to revise decompositions as new observations arrive. We extend SuperFlex to an \textit{incremental} setting in which primitives serve not merely as an output representation, but as an explicit, updatable 3D memory.

\section{\textbf{\method{}}}

\subsection{Problem statement}
\label{sec:problem}
Given an RGB-D video with object masks and cameras, we obtain partial object point clouds in a common coordinate frame. Cameras and masks may be provided or estimated online. We formulate reconstruction independently for each object and omit the object index for clarity. Let $S=\{\mathcal{P}^t\}_{t=1}^T$, with $\mathcal{P}^t\in\mathbb{R}^{N\times3}$, denote its observations.

Our goal is to incrementally reconstruct the object using at most $P$ superquadrics. Following SuperFlex~\cite{tavernini2026superflex}, each primitive $p\in\{1,\dots,P\}$ has parameters $\Theta_p\in\mathbb{R}^{23}$ (2 for shape, 3 for scale, 3 for translation, 4 for the rotation quaternion, 2 for tapering, and 3 + 6 for bending) and an existence probability $\mathbf{e}_p\in[0,1]$.

We maintain a fixed-size state $\mathcal{F}_{SQ}^t\in\mathbb{R}^{P\times D}$ consisting of $P$ latent superquadric tokens, each with $D$ feature channels.\footnote{Following SuperFlex, we maintain a register token, omitted from notation. It is updated with the state but excluded from primitive prediction.}
As illustrated in Fig.~\ref{fig:method}, at each step a PVCNN encoder~\cite{liu2019point} extracts point features $\mathcal{F}_{PC}^{t+1}\in\mathbb{R}^{N\times D}$ from the incoming observation. A recurrent aggregator $\mathcal{R}$ updates the state:
\begin{equation}
    \mathcal{F}_{SQ}^{t+1}
    = \mathcal{R}\left(
        \mathcal{F}_{SQ}^t,\mathcal{F}_{PC}^{t+1}
    \right).
\end{equation}
A regression head $\mathcal{Q}$, consisting of linear layers applied independently to each token with shared weights, predicts the primitive parameters and existence probabilities:
\begin{equation}
    \{\Theta_p^{t+1},\mathbf{e}_p^{t+1}\}_{p=1}^{P}
    = \mathcal{Q}\left(\mathcal{F}_{SQ}^{t+1}\right).
\end{equation}
The state can therefore be decoded after every observation, without storing or revisiting previous point clouds.

\subsection{Recurrent aggregator}
\label{sec:gating}
We propose a recurrent aggregator (Fig.~\ref{fig:method}) comprising a decoder $\mathcal{D}$ incorporating incoming point features and a gated state update $\mathcal{G}$ combining the previous and refined states:
\begin{align}
    \tilde{\mathcal{F}}_{SQ}^{t+1}
    &= \mathcal{D}\left(
        \mathcal{F}_{SQ}^{t},\mathcal{F}_{PC}^{t+1}
    \right),\\
    \mathcal{F}_{SQ}^{t+1}
    &= \mathcal{G}\left(
        \mathcal{F}_{SQ}^{t},
        \tilde{\mathcal{F}}_{SQ}^{t+1}
    \right).
\end{align}

\myparagraph{Decoder refinement.}
We use the SuperFlex transformer decoder $\mathcal{D}$, which performs $L$ refinement iterations, each comprising self-attention among the superquadric tokens, cross-attention to the incoming point features, and a feed-forward layer. Unlike single-pass decomposition, which initializes the tokens for each input, we refine the state accumulated from previous observations.

We initialize $\mathcal{F}_{SQ}^{0}$ with zero tokens and a sinusoidal positional encoding. Subsequent updates carry the tokens forward without re-adding the encoding.

\myparagraph{Gated state update.}
Each observation reveals only part of the object. The update must therefore incorporate new geometry while preserving information about parts currently out of view. We use a learned gate to control this balance. %

The state consists of $P$ superquadric tokens, each represented by a $D$-dimensional feature vector. For each token, we concatenate its refined and previous feature vectors and apply a shared linear layer followed by a sigmoid. This produces one gating weight per feature dimension, or channel:
\begin{equation}
    \mathbf{w}^{t+1}
    = \mathrm{sigmoid}\left(
        W_g\left[
            \tilde{\mathcal{F}}_{SQ}^{t+1}
            \,\|\,\mathcal{F}_{SQ}^{t}
        \right]+\mathbf{b}_g
    \right)
    \in(0,1)^{P\times D},
\end{equation}
where $W_g$ and $\mathbf{b}_g$ are the learned weight matrix and bias, and $[\cdot\,\|\,\cdot]$ denotes channel-wise concatenation.
The gated state update combines the two states using these weights, with $\odot$ denoting element-wise multiplication:
\begin{equation}
    \mathcal{G}\left(
        \mathcal{F}_{SQ}^{t},
        \tilde{\mathcal{F}}_{SQ}^{t+1}
    \right)
    =
    \mathbf{w}^{t+1}\odot\tilde{\mathcal{F}}_{SQ}^{t+1}
    +
    \left(1-\mathbf{w}^{t+1}\right)
    \odot\mathcal{F}_{SQ}^{t}.
\end{equation}
Predicting a weight for each channel allows features within a token to be retained or updated, rather than blending the token with a single weight. We initialize $W_g$ and $\mathbf{b}_g$ to zero, so the gate initially averages the previous and refined states.

\subsection{Training}
\label{sec:training}
\myparagraph{Random sequence sampling.}
We initialize \method{} with pretrained SuperFlex weights and train it on video sequences. For each batch, we uniformly sample a sequence length $T$ from $\{1,\dots,T_{\max}\}$. Starting from the initial state $\mathcal{F}_{SQ}^{0}$, the model processes $T$ views sequentially, updating its state after each observation; this corresponds to unrolling the model for $T$ steps. Following Choy et al.~\cite{choy20163d}, we compute the loss only on $\mathcal{Q}(\mathcal{F}_{SQ}^{T})$, the decomposition decoded after the last view of the sampled sequence. This avoids decoding and supervising every intermediate state, reducing computation and memory. Varying $T$ provides supervision after different numbers of observations.

\myparagraph{Truncated backpropagation.}
Backpropagating through all $T$ requires storing activations at each step, so training memory grows with sequence length. We use Truncated Backpropagation Through Time (TBPTT)~\cite{werbos1990backprop} to limit this cost. The model processes all $T$ views, but the first $\max(0,T-K)$ updates are performed without storing activations. The state is detached from the computation graph, and gradients propagate through the final $\min(T,K)$ updates. Thus, the final prediction incorporates all observations, while activation memory is bounded by $K$ steps rather than $T_{\max}$. Sampling $T$ places the final loss at different sequence positions, training the model to update states accumulated over different observation histories.

\myparagraph{Loss.}
As in~\cite{choy20163d} we supervise our model using decompositions of \textit{complete} point clouds. We obtain these decompositions using SuperFlex~\cite{tavernini2026superflex} as a teacher, matching predicted and target primitives with Hungarian algorithm. The matched predictions are supervised with the following loss:
\begin{equation}
    \mathcal{L}_{SS}
    = \lambda_e\mathcal{L}_e
    + \mathcal{L}_{CD}
    + \mathcal{L}_{CD}^{f} \, ,
\end{equation}
where $\mathcal{L}_e$ supervises existence probabilities with binary cross-entropy and $\mathcal{L}_{CD}$ measures surface Chamfer distance over matched existing target primitives. The auxiliary term $\mathcal{L}_{CD}^{f}$ uses the target translation and removes deformations from both primitives, isolating shape, scale, and rotation errors. We additionally use a differentiable IoU loss between the predicted primitives' soft union and the complete object's occupancy.

\myparagraph{Sequence normalization.}
SuperFlex normalizes inputs using the complete object's extent, which is unknown in a stream. We instead center the first view $\mathcal{P}^1$ at the origin and uniformly scale it to fit the unit cube. Since the posed views already share a gravity-aligned frame, we preserve their orientation and apply the same translation and scale to all views and supervision points.

\myparagraph{Data augmentation.}
We follow SuperFlex's augmentation~\cite{tavernini2026superflex}, omitting scaling and translation because sequence normalization cancels them. To account for varying object orientations and gravity-alignment errors, we retain vertical-axis rotations sampled uniformly from $[-180^\circ,180^\circ]$ and horizontal-axis tilts from $[-7.5^\circ,7.5^\circ]$.
\section{Experimental setup}
\label{sec:setup}
\begin{table*}[t!]
    \centering
    \ifdefined\numw\else\newlength\numw\fi
\settowidth{\numw}{\textbf{IoU} $\boldsymbol{\uparrow}$}%
\resizebox{\ifdim\width>\linewidth\linewidth\else\width\fi}{!}{%
\begin{tabular}{l c *{12}{w{c}{\numw}} *{2}{w{r}{\numw}}}
\toprule
\multirow{3}{*}{\textbf{Method}}
& \multirow{3}{*}{\textbf{Streaming}}
& \multicolumn{4}{c}{\textbf{ShapeNet}}
& \multicolumn{4}{c}{\textbf{ASE}}
& \multicolumn{4}{c}{\textbf{ADT}} \\
&
& \multicolumn{4}{c}{\small 7,648 objects / 7,648 streams}
& \multicolumn{4}{c}{\small 551 objects / 4,624 streams}
& \multicolumn{4}{c}{\small 177 objects / 1,232 streams}
& \multicolumn{1}{w{c}{\numw}}{\textbf{Mem.}} & \multicolumn{1}{w{c}{\numw}}{\textbf{Runt.}} \\
\cmidrule(lr){3-6}
\cmidrule(lr){7-10}
\cmidrule(lr){11-14}
&
& \textbf{IoU} $\boldsymbol{\uparrow}$ & \textbf{F1} $\boldsymbol{\uparrow}$ & \textbf{L1} $\boldsymbol{\downarrow}$ & \textbf{L2} $\boldsymbol{\downarrow}$
& \textbf{IoU} $\boldsymbol{\uparrow}$ & \textbf{F1} $\boldsymbol{\uparrow}$ & \textbf{L1} $\boldsymbol{\downarrow}$ & \textbf{L2} $\boldsymbol{\downarrow}$
& \textbf{IoU} $\boldsymbol{\uparrow}$ & \textbf{F1} $\boldsymbol{\uparrow}$ & \textbf{L1} $\boldsymbol{\downarrow}$ & \textbf{L2} $\boldsymbol{\downarrow}$
& \multicolumn{1}{w{c}{\numw}}{\textbf{MB} $\boldsymbol{\downarrow}$} & \multicolumn{1}{w{c}{\numw}}{\textbf{s} $\boldsymbol{\downarrow}$} \\
\midrule
\textcolor{oraclefg}{\fullcloud\ (oracle)} & \textcolor{oraclefg}{\ding{55}}
& \textcolor{oraclefg}{0.720} & \textcolor{oraclefg}{0.372} & \textcolor{oraclefg}{1.529} & \textcolor{oraclefg}{0.043}
& \textcolor{oraclefg}{0.700} & \textcolor{oraclefg}{0.218} & \textcolor{oraclefg}{2.172} & \textcolor{oraclefg}{0.093}
& \textcolor{oraclefg}{0.592} & \textcolor{oraclefg}{0.225} & \textcolor{oraclefg}{2.115} & \textcolor{oraclefg}{0.088}
& \multicolumn{1}{w{c}{\numw}}{\textcolor{oraclefg}{--}} & \multicolumn{1}{w{c}{\numw}}{\textcolor{oraclefg}{--}} \\

\addlinespace[3pt]
\randomhistory & \ding{55}
& 0.537 & 0.228 & 2.243 & 0.100
& 0.552 & \cellcolor{secondbg}0.144 & 3.408 & 0.793
& 0.407 & \cellcolor{secondbg}0.118 & 4.509 & 1.138
& 379.6 & 0.156\rlap{$^\dagger$} \\

\farthesthistory & \ding{55}
& \cellcolor{secondbg}0.545 & \cellcolor{secondbg}0.231 & \cellcolor{secondbg}2.205 & \cellcolor{secondbg}0.096
& \cellcolor{secondbg}0.578 & 0.140 & \cellcolor{secondbg}3.026 & \cellcolor{secondbg}0.235
& 0.411 & \cellcolor{secondbg}0.118 & \cellcolor{bestbg}4.072 & \cellcolor{secondbg}0.513
& 379.6 & 65.344\rlap{$^\dagger$} \\

\randombuffer & \ding{51}
& 0.529 & 0.222 & 2.299 & 0.106
& 0.459 & 0.128 & 4.193 & 0.980
& 0.344 & 0.107 & 5.724 & 1.311
& \cellcolor{secondbg}5.7 & \cellcolor{secondbg}0.019 \\

\farthestbuffer & \ding{51}
& \cellcolor{secondbg}0.545 & \cellcolor{secondbg}0.231 & 2.206 & \cellcolor{secondbg}0.096
& 0.575 & 0.140 & 3.076 & 0.301
& \cellcolor{secondbg}0.413 & 0.117 & \cellcolor{secondbg}4.073 & \cellcolor{bestbg}0.510
& \cellcolor{secondbg}5.7 & 0.056 \\

\method & \ding{51}
& \cellcolor{bestbg}0.633 & \cellcolor{bestbg}0.313 & \cellcolor{bestbg}1.827 & \cellcolor{bestbg}0.069
& \cellcolor{bestbg}0.629 & \cellcolor{bestbg}0.151 & \cellcolor{bestbg}2.744 & \cellcolor{bestbg}0.157
& \cellcolor{bestbg}0.427 & \cellcolor{bestbg}0.122 & 4.124 & 0.615
& \cellcolor{bestbg}1.0 & \cellcolor{bestbg}0.014 \\

\bottomrule
\end{tabular}%
}

    \vspace{-2.9pt}
    \caption{\textbf{Main results on ShapeNet, ASE and ADT with ground-truth cameras.} Each object is evaluated on all its streams; each dataset's header gives their number. ADT: the objects static in their sequence, for the 10 sequences of Tab.~\ref{tab:online}, at every frame. We report the last step, averaged over the streams of each object, then over objects. L1 and L2 are $\times100$. Cost is per ADT scene, updating all visible objects at each keyframe in batches of 16 (mean over ten sequences, RTX 5090 GPU): memory is the storage retained between keyframes, runtime the mean time per keyframe, or ($^\dagger$) the time of the single final pass. In all tables, the best and second-best non-oracle results within each dataset, block or setting are dark and light purple, respectively.}
    \label{tab:main}
    \vspace{-5pt}
\end{table*}

\begin{figure*}[t]
    \centering
    \includegraphics[width=\linewidth]{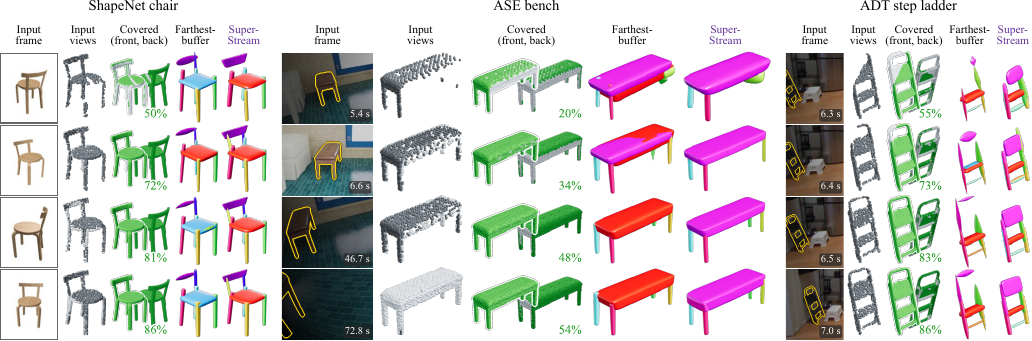}\par
    \vspace{-2.4pt}
    \caption{\textbf{Decompositions along the stream} with ground-truth cameras: a chair from ShapeNet, a bench from ASE and a step ladder from ADT. Each block shows one stream at four of its steps, one per row, with the surface coverage after each. From left to right: the input frame of the step, with the object outlined in yellow and the time since the start of the video, the input views so far (the earlier ones in light gray), the surface observed so far (green) seen from the front and from the back, and the decompositions of \farthestbuffer{} and \method{}.}
    \label{fig:quali_1}
\end{figure*}

\myparagraph{Datasets.}
We evaluate on three datasets, using the object-level splits of SuperFlex~\cite{tavernini2026superflex} for ShapeNet and ASE. \textit{ShapeNet}~\cite{chang2015shapenet} is a large object-level dataset which we use for comparison with superquadric decomposition baselines. We use the 13 ShapeNet categories rendered by Choy et al.~\cite{choy20163d}, with 27,808 training and 7,648 test objects. Each object provides one stream of 24 views in a fixed order. \textit{Aria Synthetic Environments (ASE)}~\cite{avetisyan2024scenescript} is a synthetic scene-level dataset of rendered egocentric trajectories through scenes populated with objects from Amazon Berkeley Objects (ABO)~\cite{collins2022abo}, with realistic camera trajectories and object occlusions as in real scenes. We use 4,488 training and 551 test ABO objects; each provides one stream per placement in a scene, giving 4,624 test streams of about 115 views each. \textit{Aria Digital Twin (ADT)}~\cite{pan2023aria} provides real egocentric video captured with Project Aria glasses~\cite{engel2023project} at 30\,fps, together with ground-truth (GT) depth, instance masks, camera poses, and 3D object models. We evaluate on the first ten kitchen and living-room sequences (seq131, seq133--138, seq140--142), each about 100\,s long, keeping, in each sequence, only the objects that do not move in it (no ground-truth surface point moves more than 1\,cm) and that have a 3D asset.

\myparagraph{Metrics.}
We evaluate every decomposition against the complete object, keeping the target fixed throughout the stream. Following SuperFlex~\cite{tavernini2026superflex}, we report volumetric IoU, F1 score, and Chamfer-L1 (L1) and Chamfer-L2 (L2) distances, with both distances multiplied by 100. Final-step metrics are averaged first over the streams of each object, then over objects. For estimated camera poses, we report Absolute Trajectory Error (ATE): the root mean square distance between estimated and ground-truth keyframe camera centers after similarity alignment, averaged over the ten ADT sequences.

\myparagraph{Evaluation settings.}
\label{sec:eval_settings}
We first evaluate aggregation with ground-truth inputs, then assess robustness on real videos using estimated cameras and predicted masks. The evaluation settings are detailed below.

\emph{Ground-truth inputs.}
On all datasets, we use ground-truth depth, instance masks, object identities, and cameras to isolate reconstruction quality from segmentation and camera errors. %

\emph{Estimated cameras.}
On ADT, we replace the ground-truth cameras with online estimates from LingBot-Map~\cite{chen2026geometric}, DPVO~\cite{teed2023deep}, and StreamVGGT~\cite{zhuo2026streaming}, keeping ground-truth masks. Each tracker selects its own views, so evaluated streams may differ. Camera estimation itself remains online, but three quantities come from the ground truth: the gravity direction at the first keyframe, taken from the ground-truth camera as an IMU would provide; the monocular metric scale, the scale component of a similarity alignment between each tracker's keyframe trajectory and the ground-truth one~\cite{umeyama1991least}; for evaluation, we compensate for the average displacement caused by camera drift, so that a reconstruction is not penalized solely for being globally translated. We shift the ground-truth object using the observed points and camera poses, independently of the predicted reconstruction. Misalignment between views and shape errors remain uncorrected.

\emph{Predicted instance masks.}
We evaluate ADT with SAM~2~\cite{ravi2025sam} masks and LingBot-Map's cameras, using either ground-truth identities to isolate segmentation errors or SAM~2 identities to include association errors. Mask generation, association, and filtering details are in the supplementary material.

\begin{figure}[t]
    \vspace{-9.8pt}
    \centering
    \includegraphics[width=\linewidth]{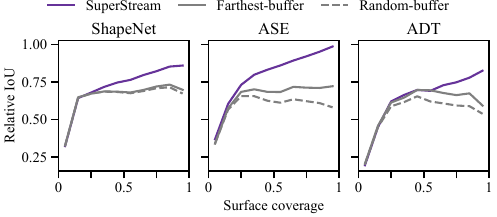}\par
    \vspace{-3.1pt}
    \caption{\textbf{IoU vs.\ surface coverage.} Reconstruction IoU relative to \fullcloud{} on the same object as coverage increases, with ground-truth cameras, depth and masks on the streams of Tab.~\ref{tab:main}.}
    \label{fig:coverage}
    \vspace{-10pt}
\end{figure}

\begin{table*}[t]
    \centering
    \setlength{\tabcolsep}{4pt}
\renewcommand{\arraystretch}{1.12}
\resizebox{\ifdim\width>\linewidth\linewidth\else\width\fi}{!}{%
\begin{tabular}{l c cccc cccc cccc cccc}
\toprule
\multirow{3}{*}{\textbf{Method}}
& \multirow{3}{*}{\textbf{Streaming}}
& \multicolumn{4}{c}{\textbf{GT}}
& \multicolumn{4}{c}{\textbf{LingBot-Map}}
& \multicolumn{4}{c}{\textbf{DPVO}}
& \multicolumn{4}{c}{\textbf{StreamVGGT}} \\
&
& \multicolumn{4}{c}{\small ATE: 0.0 cm}
& \multicolumn{4}{c}{\small ATE: 4.7 cm}
& \multicolumn{4}{c}{\small ATE: 12.0 cm}
& \multicolumn{4}{c}{\small ATE: 26.0 cm} \\
\cmidrule(lr){3-6}
\cmidrule(lr){7-10}
\cmidrule(lr){11-14}
\cmidrule(lr){15-18}
&
& \textbf{IoU} $\boldsymbol{\uparrow}$ & \textbf{F1} $\boldsymbol{\uparrow}$ & \textbf{L1} $\boldsymbol{\downarrow}$ & \textbf{L2} $\boldsymbol{\downarrow}$
& \textbf{IoU} $\boldsymbol{\uparrow}$ & \textbf{F1} $\boldsymbol{\uparrow}$ & \textbf{L1} $\boldsymbol{\downarrow}$ & \textbf{L2} $\boldsymbol{\downarrow}$
& \textbf{IoU} $\boldsymbol{\uparrow}$ & \textbf{F1} $\boldsymbol{\uparrow}$ & \textbf{L1} $\boldsymbol{\downarrow}$ & \textbf{L2} $\boldsymbol{\downarrow}$
& \textbf{IoU} $\boldsymbol{\uparrow}$ & \textbf{F1} $\boldsymbol{\uparrow}$ & \textbf{L1} $\boldsymbol{\downarrow}$ & \textbf{L2} $\boldsymbol{\downarrow}$ \\
\midrule
\textcolor{oraclefg}{\fullcloud\ (oracle)} & \textcolor{oraclefg}{\ding{55}}
& \textcolor{oraclefg}{0.596} & \textcolor{oraclefg}{0.226} & \textcolor{oraclefg}{2.099} & \textcolor{oraclefg}{0.086}
& \textcolor{oraclefg}{0.597} & \textcolor{oraclefg}{0.224} & \textcolor{oraclefg}{2.112} & \textcolor{oraclefg}{0.087}
& \textcolor{oraclefg}{0.601} & \textcolor{oraclefg}{0.224} & \textcolor{oraclefg}{2.103} & \textcolor{oraclefg}{0.086}
& \textcolor{oraclefg}{0.605} & \textcolor{oraclefg}{0.228} & \textcolor{oraclefg}{2.083} & \textcolor{oraclefg}{0.085} \\

\addlinespace[3pt]
\randomhistory & \ding{55}
& 0.369 & 0.109 & 4.580 & 0.600
& \cellcolor{secondbg}0.248 & 0.043 & 9.747 & 2.485
& \cellcolor{secondbg}0.215 & 0.034 & 16.460 & \cellcolor{secondbg}14.149
& 0.177 & 0.021 & 24.023 & 24.600 \\

\farthesthistory & \ding{55}
& \cellcolor{secondbg}0.381 & \cellcolor{secondbg}0.111 & \cellcolor{secondbg}4.446 & \cellcolor{secondbg}0.580
& 0.241 & 0.038 & 9.843 & 2.529
& 0.214 & 0.034 & 16.419 & 15.622
& 0.178 & 0.021 & 23.670 & 25.253 \\

\randombuffer & \ding{51}
& 0.353 & 0.102 & 4.803 & 0.652
& 0.245 & \cellcolor{secondbg}0.055 & \cellcolor{secondbg}9.426 & \cellcolor{secondbg}2.441
& 0.208 & \cellcolor{secondbg}0.040 & 16.580 & 15.257
& \cellcolor{secondbg}0.180 & \cellcolor{secondbg}0.026 & \cellcolor{secondbg}23.324 & \cellcolor{secondbg}24.397 \\

\farthestbuffer & \ding{51}
& \cellcolor{secondbg}0.381 & \cellcolor{secondbg}0.111 & 4.449 & \cellcolor{bestbg}0.577
& 0.240 & 0.038 & 9.842 & 2.519
& 0.214 & 0.034 & \cellcolor{secondbg}16.411 & 15.285
& 0.177 & 0.021 & 23.735 & 25.447 \\

\method & \ding{51}
& \cellcolor{bestbg}0.420 & \cellcolor{bestbg}0.125 & \cellcolor{bestbg}4.053 & 0.586
& \cellcolor{bestbg}0.351 & \cellcolor{bestbg}0.103 & \cellcolor{bestbg}5.251 & \cellcolor{bestbg}0.849
& \cellcolor{bestbg}0.285 & \cellcolor{bestbg}0.078 & \cellcolor{bestbg}10.309 & \cellcolor{bestbg}5.036
& \cellcolor{bestbg}0.247 & \cellcolor{bestbg}0.058 & \cellcolor{bestbg}15.888 & \cellcolor{bestbg}14.579 \\

\bottomrule
\end{tabular}%
}

    \vspace{-3.1pt}
    \caption{\textbf{Results on ADT with cameras from online trackers.} Each block uses one camera source with ground-truth depth, masks, and calibration. Trackers select their own keyframes, so objects and streams differ across blocks. Final-step metrics are averaged first over the streams of each object, then over objects. L1 and L2 are $\times100$.}
    \label{tab:online}
\end{table*}

\begin{figure*}[t]
    \centering
    \includegraphics[width=\linewidth]{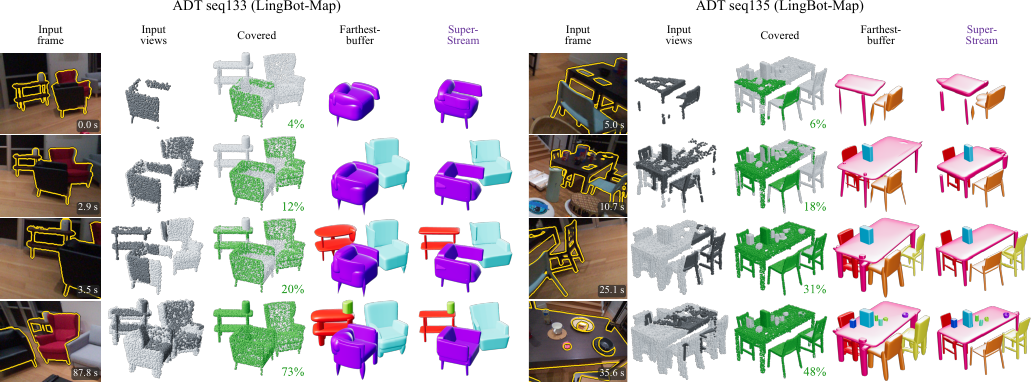}\par
    \vspace{-2.6pt}
    \caption{\textbf{Decompositions along the stream with LingBot-Map's cameras} on ADT, with ground-truth depth: two groups of objects from two sequences. Each block shows one group at four of LingBot-Map's keyframes, one per row, with the surface coverage after each (the mean over its objects). Columns as in Fig.~\ref{fig:quali_1}, with the observed surface seen from the front only and the group's objects outlined in yellow in the input frame. The views and the decompositions are drawn where the online cameras place them, so that their drift shows; the observed surface (green) is placed by the ground truth.}
    \label{fig:quali_2}
    \vspace{-13pt}
\end{figure*}

\myparagraph{Baselines.}
\label{sec:baselines}
We adapt SuperFlex~\cite{tavernini2026superflex} to incremental reconstruction through explicit point-cloud aggregation. Aggregation baselines use SuperFlex-R, the robust variant of SuperFlex fine-tuned for partial point clouds. The oracle uses the original SuperFlex checkpoint, trained on complete point clouds, matching its complete-object input. Following SuperFlex, we use 4,096 points per view and decomposition. Each input cloud is normalized to the unit cube before decomposition, and predicted primitives are mapped back to the stream's frame for scoring. We compare \method{} with (i) \emph{\fullcloud{} (oracle)}, which decomposes the complete object point cloud, including geometry not yet observed in the stream; (ii) \emph{\randomhistory{} and \farthesthistory{} (offline)}, which retain all $4{,}096T$ observed points, where $T$ is the number of views in the stream. After the final view, they select 4,096 points using uniform random sampling or farthest point sampling (FPS), respectively, and apply SuperFlex-R once. Memory grows linearly with $T$; (iii) \emph{\randombuffer{} and \farthestbuffer{} (online)}, which maintain a 4,096-point buffer initialized from the first view. Each incoming view is merged with the buffer and subsampled to 4,096 points using uniform random sampling or FPS, respectively. SuperFlex-R decomposes the updated buffer at every step. %

\begin{figure}[t]
    \centering
    \includegraphics[width=\linewidth]{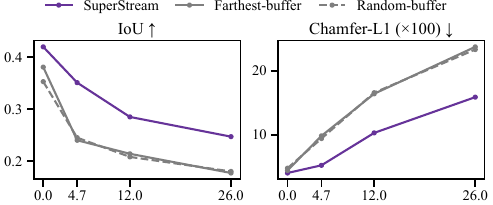}\par
    \vspace{-3.4pt}
    \caption{\textbf{Robustness to camera ATE on ADT.} IoU and L1; F1 and L2 in the supp. Cameras are ground truth (0\,cm), LingBot-Map (4.7\,cm), DPVO (12.0\,cm), and StreamVGGT (26.0\,cm).}
    \label{fig:camera_error}
    \vspace{-10pt}
\end{figure}

\myparagraph{Implementation details.}
We use $P=16$ superquadrics, as in SuperFlex, and train with $T_{\max}=100$ and TBPTT over the last $K=5$ steps (Sec.~\ref{sec:training}). Each training window is drawn from ShapeNet or ASE with equal probability (see the supp.). ShapeNet windows longer than 24 views repeat the view sequence; ASE windows sample views in temporal order with a fixed stride drawn uniformly from 1 to 30 frames. 
We train for 100k steps with batch size 16 using Adam~\cite{kingma2015adam} with a one-cycle learning-rate schedule (cosine annealing)~\cite{smith2019super} and peak learning rate $10^{-4}$. We clip the gradient norm at 1. Training takes approximately 24 hours on a single NVIDIA A100 GPU.

At test time, each object stream begins at its first view with at least 1,024 points. We express observations in the tracker frame, applying the calibrated scale and an initial rotation that aligns gravity at the first keyframe with the vertical axis. Subsequent orientation drift is left uncorrected.

\section{Results}
\label{sec:results}
We evaluate reconstruction quality and efficiency with ground-truth cameras in Sec.~\ref{sec:main_results}, robustness to estimated poses in Sec.~\ref{sec:estimated_cameras} and predicted masks, including real-world recordings in Sec.~\ref{sec:predicted_masks}, and include ablations in Sec.~\ref{sec:ablations}.

\begin{table*}[t]
    \centering
    \resizebox{\ifdim\width>\linewidth\linewidth\else\width\fi}{!}{%
\begin{tabular}{l c cccc cccc cccc}
\toprule
\multirow{3}{*}{\textbf{Method}}
& \multirow{3}{*}{\textbf{Streaming}}
& \multicolumn{4}{c}{\textbf{GT masks, GT identity}}
& \multicolumn{4}{c}{\textbf{SAM 2 masks, GT identity}}
& \multicolumn{4}{c}{\textbf{SAM 2 masks, SAM 2 identity}} \\
&
& \multicolumn{4}{c}{\small tracked: 1,155 / 1,155}
& \multicolumn{4}{c}{\small tracked: 773 / 1,155}
& \multicolumn{4}{c}{\small tracked: 710 / 1,155} \\
\cmidrule(lr){3-6}
\cmidrule(lr){7-10}
\cmidrule(lr){11-14}
&
& \textbf{IoU} $\boldsymbol{\uparrow}$ & \textbf{F1} $\boldsymbol{\uparrow}$ & \textbf{L1} $\boldsymbol{\downarrow}$ & \textbf{L2} $\boldsymbol{\downarrow}$
& \textbf{IoU} $\boldsymbol{\uparrow}$ & \textbf{F1} $\boldsymbol{\uparrow}$ & \textbf{L1} $\boldsymbol{\downarrow}$ & \textbf{L2} $\boldsymbol{\downarrow}$
& \textbf{IoU} $\boldsymbol{\uparrow}$ & \textbf{F1} $\boldsymbol{\uparrow}$ & \textbf{L1} $\boldsymbol{\downarrow}$ & \textbf{L2} $\boldsymbol{\downarrow}$ \\
\midrule
\randomhistory & \ding{55}
& \cellcolor{secondbg}0.253 & 0.045 & 9.421 & 2.130
& 0.242 & 0.060 & 8.924 & 2.209
& \cellcolor{secondbg}0.259 & \cellcolor{secondbg}0.070 & 11.944 & 23.197 \\

\farthesthistory & \ding{55}
& 0.246 & 0.039 & 9.531 & 2.155
& \cellcolor{secondbg}0.243 & 0.059 & 8.762 & 2.142
& 0.257 & 0.069 & 12.058 & 25.840 \\

\randombuffer & \ding{51}
& 0.244 & \cellcolor{secondbg}0.059 & \cellcolor{secondbg}9.028 & \cellcolor{secondbg}2.082
& 0.233 & \cellcolor{secondbg}0.068 & \cellcolor{secondbg}8.522 & \cellcolor{secondbg}2.035
& 0.247 & \cellcolor{secondbg}0.070 & \cellcolor{secondbg}11.418 & \cellcolor{bestbg}17.185 \\

\farthestbuffer & \ding{51}
& 0.244 & 0.039 & 9.523 & 2.153
& 0.242 & 0.059 & 8.768 & 2.143
& 0.256 & \cellcolor{secondbg}0.070 & 12.042 & 25.785 \\

\method & \ding{51}
& \cellcolor{bestbg}0.370 & \cellcolor{bestbg}0.111 & \cellcolor{bestbg}4.541 & \cellcolor{bestbg}0.664
& \cellcolor{bestbg}0.301 & \cellcolor{bestbg}0.115 & \cellcolor{bestbg}6.302 & \cellcolor{bestbg}1.540
& \cellcolor{bestbg}0.287 & \cellcolor{bestbg}0.109 & \cellcolor{bestbg}10.934 & \cellcolor{secondbg}20.783 \\

\bottomrule
\end{tabular}%
}

    \vspace{-2.9pt}
    \caption{\textbf{Predicted instance masks.} Final metrics on ADT with LingBot-Map's cameras, ground-truth depth, and drift correction, using ground-truth masks, SAM~2 masks with ground-truth identities, or SAM~2 masks and tracking. \emph{Tracked} counts streams reaching an initial view of at least 1,024 points. All settings are evaluated on their 657 shared streams. L1 and L2 are $\times100$.}
    \vspace{-10pt}
    \label{tab:masks}
\end{table*}

\begin{figure}[t]
    \centering
    \includegraphics[width=0.92\linewidth]{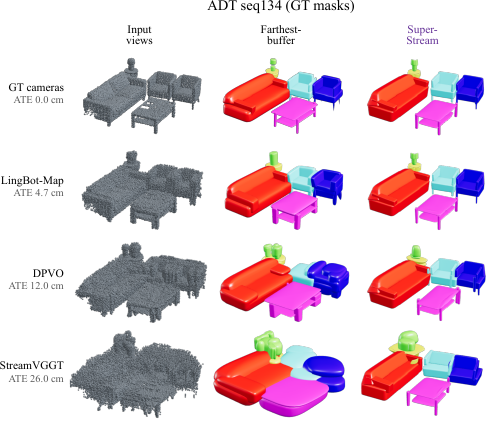}\par
    \vspace{-3.1pt}
    \caption{\textbf{Final decompositions with estimated cameras} on ADT, with ground-truth depth and masks: the input views and the decompositions of \farthestbuffer{} and \method{} for a group of objects at the end of its stream, with ground-truth cameras and each tracker's cameras (ATE from Tab.~\ref{tab:online}).}
    \label{fig:quali_tracker}
    \vspace{-10pt}
\end{figure}

\subsection{Ground-truth cameras}
\label{sec:main_results}

\myparagraph{Quantitative results.} With exact cameras (Tab.~\ref{tab:main}), \method{} achieves the best IoU and F1 on every dataset, and the best results on all metrics on ShapeNet and ASE. On ADT, \farthesthistory{} and \farthestbuffer{} have slightly lower Chamfer distances. Among the baselines, \farthesthistory{} matches \farthestbuffer{} in IoU, so subsampling the buffer at every step loses almost no information. Subsampling at random, instead, forgets: each update of \randombuffer{} keeps a random 4,096 of the distinct merged points, so on the long streams of ASE and ADT its early views are lost. \method{} is also the cheapest method per ADT scene in memory and runtime (Tab.~\ref{tab:main}).

\myparagraph{Qualitative results.} Fig.~\ref{fig:quali_1} compares intermediate decompositions as surface coverage increases. \method{} maintains a consistent chair structure, recovers the bench's seat and legs from a few partial views, and assembles the ladder's rails, steps and top platform as more of it becomes visible. \farthestbuffer{} fragments the bench's seat at low coverage and leaves the ladder as a few scattered parts, whereas \method{} keeps a coherent structure. Since \farthestbuffer{} decomposes its buffer anew at every step, its parts swap identities, e.g.\ the chair's seat turns from blue to red and back, while \method{}'s stay fixed.

\myparagraph{Aggregation along the stream.}
We track reconstruction quality against surface coverage, which measures how much of the object's complete surface has been observed so far. Coverage computation and aggregation details are provided in the Supp. Fig.~\ref{fig:coverage} shows that \method{} consistently benefits more from increasing coverage than the point-buffer baselines. %
This indicates that its final accuracy reflects more effective aggregation and retention of observed geometry.

\subsection{Estimated cameras} 
\label{sec:estimated_cameras}

\myparagraph{Quantitative results.} With cameras estimated by online trackers (Tab.~\ref{tab:online}), \method{} achieves the highest IoU and F1 and the lowest Chamfer distances under every tracker, exceeding the best baseline in final IoU by $0.07$--$0.10$. It also outperforms both history-based variants: accumulating past observations alone is insufficient under camera errors. With LingBot-Map, \method{} reaches $0.351$ IoU, close to its ground-truth-camera result of $0.420$.

\myparagraph{Qualitative results.} Fig.~\ref{fig:quali_2} follows two groups of objects along LingBot-Map's stream. As camera ATE increases, \method{} maintains the highest IoU and lowest L1 (Fig.~\ref{fig:camera_error}). Fig.~\ref{fig:quali_tracker} compares the final decompositions of a third group, the living room, under every source of cameras: as the camera error grows, \farthestbuffer{} smears the objects into overlapping blobs, while \method{} keeps them nearly unchanged.

\subsection{Predicted instance masks}
\label{sec:predicted_masks}

We replace ground-truth masks on ADT with masks estimated by SAM~2~\cite{ravi2025sam}, using either ground-truth object identities or SAM~2's predicted identities across frames. %

Predicted masks reduce the number of streams initialized from 1,155 to 773 with ground-truth identities and 710 with predicted identities due to segmentation or tracking failures. On the 657 streams shared by all settings, \method{} remains best on all metrics except L2 with predicted identities (Tab.~\ref{tab:masks}). Qualitative results are provided in the supp. %

\begin{figure}[t]
    \centering
    \includegraphics[width=\linewidth]{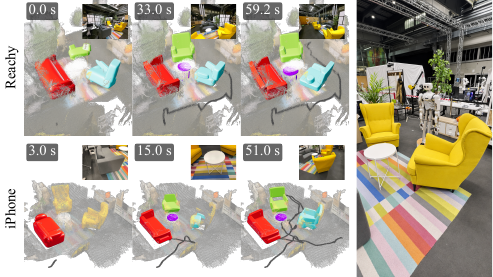}\par
    \vspace{-1.9pt}
    \caption{\textbf{Decompositions along real recordings.} \method{} incrementally reconstructs a lounge from Reachy~2's onboard camera (top) and an iPhone~13~Pro RGB-D stream (bottom). Each row shows three steps with timestamps, RGB frames, and object-colored decompositions of the sofa, armchairs, and table. Camera trajectory highlighted in gray. Right: a third-person view of Reachy~2 in the lounge.}
    \label{fig:quali_4}
\end{figure}

\myparagraph{Real recordings.}
Fig.~\ref{fig:quali_4} shows \method{} qualitatively on two recordings of a lounge, with no ground truth: one from the onboard camera of Reachy~2, with monocular depth from UniDepthV2-S~\cite{piccinelli2025unidepthv2} running online and the robot's localization, and one from an iPhone~13~Pro, with LiDAR depth and ARKit poses. Views are at about 1\,Hz, with SAM~2 masks and tracks as in the setting above, and manual identity corrections for split or switched tracks. In both, the decompositions of the sofa, armchairs, and table become more complete as the scene is explored.

\subsection{Ablations}
\label{sec:ablations}

\myparagraph{Recurrent aggregator.}
We compare four updates: no gate, a constant scalar gate, and predicted per-token or per-channel gates (ours). Per-channel gating performs best across all metrics and settings (Tab.~\ref{tab:ablations}). Removing the gate substantially lowers IoU on ASE, while finer gating improves accuracy on ADT, supporting selective feature retention and updates when aggregating partial views.

\myparagraph{Training horizon and gradient truncation.}
We vary the training horizon $T_{\max}$ and gradient truncation $K$ (Tab.~\ref{tab:ablations}). Our configuration ($T_{\max}=100$, $K=5$) achieves the best or near-best IoU across settings. Shorter training windows reduce accuracy, while longer gradient horizons provide no consistent benefit. Long observation histories thus help even when gradients span only a few recent updates.

\begin{table}[t]
    \centering
    \fontsize{7.29}{8.75}\selectfont\setlength{\tabcolsep}{4.37pt}%
    \settowidth{\groupw}{\textbf{ADT (LingBot)}}
\setlength{\groupw}{\dimexpr.5\groupw-\tabcolsep\relax}
\begin{tabular}{l *{6}{w{c}{\groupw}}}
\toprule
& \multicolumn{2}{c}{\textbf{ASE}}
& \multicolumn{2}{c}{\textbf{ADT (GT)}}
& \multicolumn{2}{c}{\textbf{ADT (LingBot)}} \\
\cmidrule(lr){2-3}
\cmidrule(lr){4-5}
\cmidrule(lr){6-7}
& \textbf{IoU} $\boldsymbol{\uparrow}$ & \textbf{L1} $\boldsymbol{\downarrow}$
& \textbf{IoU} $\boldsymbol{\uparrow}$ & \textbf{L1} $\boldsymbol{\downarrow}$
& \textbf{IoU} $\boldsymbol{\uparrow}$ & \textbf{L1} $\boldsymbol{\downarrow}$ \\
\midrule
\multicolumn{7}{l}{\textit{Recurrent aggregator}} \\
None
& 0.516 & 3.764
& 0.318 & 7.274
& 0.281 & 6.967 \\
Constant
& 0.558 & 3.306
& 0.344 & 5.681
& 0.300 & 6.530 \\
Per-token
& \cellcolor{secondbg}0.583 & \cellcolor{secondbg}2.816
& \cellcolor{secondbg}0.413 & \cellcolor{secondbg}4.188
& \cellcolor{secondbg}0.334 & \cellcolor{secondbg}5.472 \\
Per-channel (ours)
& \cellcolor{bestbg}0.629 & \cellcolor{bestbg}2.744
& \cellcolor{bestbg}0.427 & \cellcolor{bestbg}4.124
& \cellcolor{bestbg}0.351 & \cellcolor{bestbg}5.251 \\
\midrule
\multicolumn{7}{l}{\textit{Training horizon ($T_{\max}$, $K$)}} \\
20, 5
& 0.607 & 2.868
& 0.387 & 11.361
& 0.347 & 5.352 \\
50, 5
& \cellcolor{secondbg}0.626 & \cellcolor{bestbg}2.738
& 0.421 & \cellcolor{secondbg}4.157
& \cellcolor{secondbg}0.352 & \cellcolor{secondbg}5.247 \\
100, 5 (ours)
& \cellcolor{bestbg}0.629 & \cellcolor{secondbg}2.744
& \cellcolor{bestbg}0.427 & \cellcolor{bestbg}4.124
& 0.351 & 5.251 \\
100, 10
& 0.625 & 2.787
& \cellcolor{secondbg}0.423 & 4.204
& \cellcolor{bestbg}0.354 & \cellcolor{bestbg}5.167 \\
100, 20
& 0.614 & 2.852
& 0.414 & 4.294
& 0.342 & 5.324 \\
\bottomrule
\end{tabular}

    \vspace{-1.9pt}
    \caption{\textbf{Ablations.} Final IoU and L1 ($\times100$) on ASE and ADT with ground-truth cameras, and ADT with LingBot-Map's cameras. Top: replacing the previous state with the refined state (no gate), blending them with a learned scalar (constant gate), or predicting weights per token or per channel (ours). Bottom: \method{} trained with windows of up to $T_{\max}$ views and gradients through the last $K$ steps.}
    \label{tab:ablations}
\end{table}

\begin{figure}[t]
    \centering
    \includegraphics[width=\linewidth]{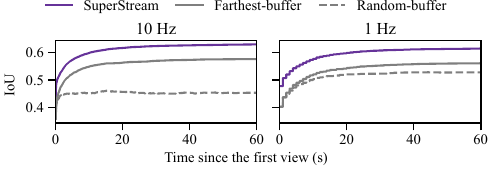}\par
    \vspace{-3.6pt}
    \caption{\textbf{Frame rate on ASE.} IoU along the stream with ground-truth cameras and views at 10 and 1\,Hz. }%
    \label{fig:rate_order}
\end{figure}

\myparagraph{Frame rate.} On ASE with ground-truth cameras, we reduce the frame rate from 10 to 1\,Hz (Fig.~\ref{fig:rate_order}); more rates are in Supp. \method{} stays more accurate than both buffer baselines at every tested rate, ending above both and staying above them along the stream after the first views, which shows robustness to sparse observations and to the order of the views. %

\section{Conclusions}
\label{sec:conclusion}

We introduced \method{}, a method for incremental superquadric reconstruction from egocentric RGB-D video. Its recurrent aggregator combines partial observations into a compact, fixed-size latent state, preserving geometry without retaining past point clouds. Experiments demonstrate improved aggregation, lower memory and runtime costs, and robustness to estimated camera poses and instance masks. Robot and smartphone recordings illustrate its applicability beyond controlled benchmarks.

\myparagraph{Limitations.}
Remaining limitations include reliance on upstream depth and difficulty recovering geometry omitted by segmentation. In this work, we consider static objects. Extending the approach to dynamic objects and jointly refining perception and reconstruction are promising directions.
\clearpage
\section*{Acknowledgments}
We acknowledge the CINECA award under the ISCRA initiative and the Bocconi University HPC infrastructure for the availability of high performance computing resources and support. This work was supported by the SNSF Advanced Grant 216260.

\myparagraph{LLM usage statement.}
In this work, we used generative AI tools (Claude Code, Codex) for three subtasks. For the related work, they helped us retrieve and discover works that solve similar problems. For research ideation and execution, they wrote the code of our visualizers and helped us test new ideas efficiently. For the writing, they made a pass over the grammar of the manuscript and suggested stylistic improvements. We reviewed all AI-assisted work: we read and carefully tested the final code used in this work, and checked the text and all the suggested literature. We take responsibility for the final content of this work, including any text, claims or artifacts produced with the aid of generative AI.

{
    \small
    \bibliographystyle{ieeenat_fullname}
    \bibliography{main}
}

\clearpage
\definecolor{densebg}{gray}{0.94}
\makeatletter
\setlength{\@fptop}{0pt}
\setlength{\@fpsep}{\floatsep}
\makeatother
\setcounter{section}{0}
\setcounter{figure}{0}
\setcounter{table}{0}
\setcounter{equation}{0}
\renewcommand{\theequation}{S\arabic{equation}}
\renewcommand{\theHsection}{S\arabic{section}}
\renewcommand{\theHfigure}{S\arabic{figure}}
\renewcommand{\theHtable}{S\arabic{table}}
\renewcommand{\theHequation}{S\arabic{equation}}

\twocolumn[{%
    \centering
    {\Large\bfseries
    \textsc{SuperStream}: Incremental Superquadric Decomposition\\
    from Egocentric Videos\par}
    \vspace{0.5em}
    {\large Supplementary Material\par}
    \vspace{1em}
}]

\renewcommand{\thetable}{S\arabic{table}}
\renewcommand{\thefigure}{S\arabic{figure}}
\renewcommand{\thesection}{S\arabic{section}}

This supplementary material provides additional analyses and implementation details. We describe the supplementary video (Sec.~\ref{sec:supp_video}) and examine robustness to frame rate and view order (Sec.~\ref{sec:supp_rate_order}), training-data composition (Sec.~\ref{sec:supp_training_data}), and predicted instance masks (Sec.~\ref{sec:supp_masks}). We then detail the surface-coverage analysis (Sec.~\ref{sec:supp_coverage}), report extended ablation results (Sec.~\ref{sec:supp_tables}), and describe stream initialization, tracker configuration, and evaluation procedures (Sec.~\ref{sec:supp_details}).

\section{Supplementary Video}
\label{sec:supp_video}
The video \texttt{demo.mp4}, included with the supplementary material, shows \method{} on ADT sequence 134 with ground-truth cameras and masks. At each keyframe, the current views of the observed objects appear as gray points and are discarded at the next one, while the superquadrics of each object are updated from its view and persist. The scene is drawn in faded RGB, and the ego camera's frustum, trail and image are shown.

\section{Frame Rate and Order}
\label{sec:supp_rate_order}

\begin{figure}[t]
    \centering
    \includegraphics[width=\linewidth]{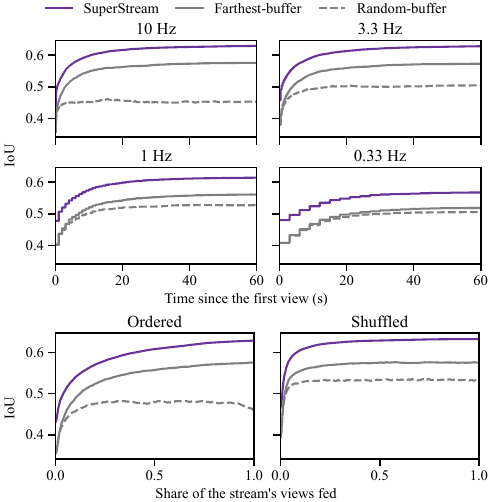}\par
    \vspace{-3.4pt}
    \caption{\textbf{Frame rate and order on ASE.} IoU of \method{}, \farthestbuffer{} and \randombuffer{} along the stream, with ground-truth cameras. Top two rows: the views at 10, 3.3, 1 and 0.33\,Hz, against the time since the first view; each stream keeps its IoU until its next view, and its last IoU after its end, so a curve steps once per view. Bottom row: the views in their order and shuffled, against the share of the stream's views fed. We average over each object's streams, then over objects: the rate rows on the 3,940 streams kept at every rate, the order row on all 4,624.}
    \label{fig:supp_rate_order}
\end{figure}

Fig.~\ref{fig:supp_rate_order} extends Fig.~9 of the main paper with additional frame rates (3.3 and 0.33\,Hz) and shuffled views on ASE with ground-truth cameras. \method{} maintains higher IoU than both buffer baselines at every rate (top). Shuffling the frames (bottom) reveals complementary geometry earlier, allowing \method{} and \farthestbuffer{} to reach high IoU after fewer views without substantially changing their final accuracy. \randombuffer{} also benefits from the more diverse recent observations, but remains less accurate. These results show that \method{} can aggregate sparse views without relying on their original temporal order.

\section{Training Data}
\label{sec:supp_training_data}

Our training combines two observation regimes: ShapeNet provides orbital views with large viewpoint changes, while ASE provides temporally ordered, partial views from egocentric trajectories. We investigate how their sampling proportions affect reconstruction and transfer to real ADT video (Tab.~\ref{tab:datamix}).

Drawing every training object with equal probability puts ASE, whose objects are far fewer, in only 13.9\% of the training windows, so we compare four mixes of ShapeNet / ASE windows (Tab.~\ref{tab:datamix}). A larger share of ASE lowers the IoU on ShapeNet but raises it on ASE and on the real video of ADT, up to the balanced mix. Training on ASE alone matches the balanced mix on ASE and ADT but loses much of its ShapeNet accuracy. The balanced mix is the best compromise, so we use that for our experiments.

\begin{table*}[ht]
    \centering
    \resizebox{\ifdim\width>\linewidth\linewidth\else\width\fi}{!}{%
\settowidth{\groupw}{\textbf{IoU} $\boldsymbol{\uparrow}$}
\begin{tabular}{l *{12}{w{c}{\groupw}}}
\toprule
\multirow{2}{*}{\textbf{ShapeNet / ASE (\%)}}
& \multicolumn{4}{c}{\textbf{ShapeNet}}
& \multicolumn{4}{c}{\textbf{ASE}}
& \multicolumn{4}{c}{\textbf{ADT (LingBot)}} \\
\cmidrule(lr){2-5}
\cmidrule(lr){6-9}
\cmidrule(lr){10-13}
& \textbf{IoU} $\boldsymbol{\uparrow}$ & \textbf{F1} $\boldsymbol{\uparrow}$ & \textbf{L1} $\boldsymbol{\downarrow}$ & \textbf{L2} $\boldsymbol{\downarrow}$
& \textbf{IoU} $\boldsymbol{\uparrow}$ & \textbf{F1} $\boldsymbol{\uparrow}$ & \textbf{L1} $\boldsymbol{\downarrow}$ & \textbf{L2} $\boldsymbol{\downarrow}$
& \textbf{IoU} $\boldsymbol{\uparrow}$ & \textbf{F1} $\boldsymbol{\uparrow}$ & \textbf{L1} $\boldsymbol{\downarrow}$ & \textbf{L2} $\boldsymbol{\downarrow}$ \\
\midrule
100 / 0
& \cellcolor{bestbg}0.669 & \cellcolor{bestbg}0.346 & \cellcolor{bestbg}1.696 & \cellcolor{bestbg}0.059
& 0.397 & 0.143 & 4.313 & 1.116
& 0.251 & \cellcolor{bestbg}0.115 & 7.897 & 3.739 \\
86.1 / 13.9
& \cellcolor{secondbg}0.659 & \cellcolor{secondbg}0.336 & \cellcolor{secondbg}1.743 & \cellcolor{secondbg}0.063
& 0.599 & 0.143 & 2.887 & 0.178
& 0.339 & \cellcolor{secondbg}0.103 & 5.597 & 1.015 \\
50 / 50 (ours)
& 0.633 & 0.313 & 1.827 & 0.069
& \cellcolor{bestbg}0.629 & \cellcolor{bestbg}0.151 & \cellcolor{bestbg}2.744 & \cellcolor{bestbg}0.157
& \cellcolor{bestbg}0.351 & \cellcolor{secondbg}0.103 & \cellcolor{secondbg}5.251 & \cellcolor{secondbg}0.849 \\
0 / 100
& 0.477 & 0.172 & 2.677 & 0.143
& \cellcolor{secondbg}0.623 & \cellcolor{secondbg}0.148 & \cellcolor{secondbg}2.789 & \cellcolor{secondbg}0.160
& \cellcolor{secondbg}0.348 & 0.095 & \cellcolor{bestbg}5.231 & \cellcolor{bestbg}0.813 \\
\bottomrule
\end{tabular}%
}

    \vspace{-2.9pt}
    \caption{\textbf{Training data mix.} Final metrics of \method{} trained with a growing share of ASE in its training windows, given as the percentage of the windows drawn from ShapeNet / ASE: ShapeNet only (100 / 0), uniform over objects (86.1 / 13.9), uniform over datasets (50 / 50, ours), and ASE only (0 / 100). L1 and L2 are $\times100$.}
    \label{tab:datamix}
\end{table*}

\section{Predicted Instance Masks}
\label{sec:supp_masks}
We provide implementation details and qualitative results for the predicted-mask experiments in Sec.~5.3 and Tab.~3 of the main paper. We evaluate SAM~2 masks with either ground-truth object identities or identities obtained through SAM~2 tracking.

\myparagraph{Mask generation and tracking.}
We run SAM~2 (Hiera-L) at 10\,Hz. Following DEVA~\cite{cheng2023tracking}, its automatic mask generator is prompted with a $64\times64$ grid of points and keeps masks with a predicted IoU above 0.88 and a stability score of at least 0.95. As in DEVA, for predicted identities, we detect new objects every fifth frame (0.5\,s), prompting only grid points outside existing tracks. A detected segment joins an existing track if their mask IoU exceeds 0.5; otherwise, it initializes a new track. SAM~2's video predictor propagates masks between detections. Tracks that remain unmatched and empty for more than 10 consecutive detection rounds are deleted.

\myparagraph{Object identities.}
With ground-truth identities, each automatic segment is given to the ground-truth instance under most of its pixels. This requires the instance to be one of the scored objects and to hold more than 70\% of the segment. The segments given to one instance are merged. With SAM~2 identities, the ground truth only names the track each object is scored with. Each track is assigned to the ground-truth object under most of its pixels over its life. Each object is then evaluated on its largest track, the one with most pixels on it. Tracks on no object are dropped.

\myparagraph{Filtering.}
Each object's mask is first eroded by 1\,px with a $3\times3$ kernel, and its pixels on a depth edge are then removed, as in MoGe~\cite{wang2025moge}: a pixel is cut when the depth range within its $3\times3$ neighbourhood exceeds 3\% of its own depth. SAM~2's masks tend to spill past an object's silhouette onto the surface behind it, and these pixels would back-project far from the object; cutting both sides of every edge removes them at the cost of a thin rim of object pixels. At each keyframe, each object's points are then cleaned in the world frame: we keep the largest DBSCAN cluster on at most 4,000 points per view (eps of 8 times the median point spacing, at least 10 points) and any cluster within half of its diagonal, then apply statistical outlier removal (20 neighbours, 3 standard deviations). Ground-truth masks are never eroded or filtered.

\begin{figure}[t]
    \centering
    \includegraphics[width=\linewidth]{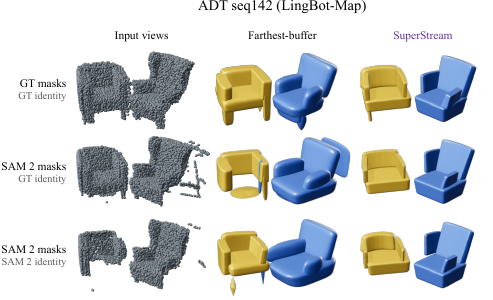}\par
    \vspace{-3.6pt}
    \caption{\textbf{Final decompositions under each mask setting} on ADT, with LingBot-Map's cameras and ground-truth depth, as in Tab. 3: an armchair and a wing chair of seq142 with ground-truth masks, with the masks of SAM~2 given the ground-truth identity, and with the masks and tracking of SAM~2 alone. Columns as in Fig. 7. An object a setting does not track is not drawn.}
    \label{fig:quali_masks}
\end{figure}

\myparagraph{Qualitative results.}
Fig.~\ref{fig:quali_masks} shows that \method{} preserves coherent chair geometry across all three mask settings. Despite missing points and background contamination in the SAM~2 inputs, it retains consistent seats, backrests, and armrests. In contrast, \farthestbuffer{} produces distorted proportions and disconnected parts, particularly for the yellow armchair under predicted masks. These examples illustrate the greater stability of our latent-state aggregation under segmentation and association errors.

\section{Surface Coverage}
\label{sec:supp_coverage}

This section details the surface-coverage analysis introduced in Sec.~5.1 and Fig. 4 of the main paper. Unlike final-step metrics, this analysis examines how effectively each method incorporates additional geometry as an object becomes more visible. We describe the coverage computation and averaging protocol, explain the use of relative IoU, and extend the analysis to the recurrent-aggregator ablation.

\myparagraph{Definition and aggregation.}
Surface coverage measures how much of the object a stream has revealed. We scale the ground-truth object so that its longest side is 1 and sample 4,096 points at random on its complete surface. After each step, a surface point is covered if it lies within 0.02 of a point from any view observed so far, registered with the ground-truth camera; once covered, it stays covered. Coverage is the fraction of covered surface points, from 0 to 1, and never decreases along the stream. The relative IoU of a step is its IoU divided by the IoU of \fullcloud{} on the same object. To obtain the relative-IoU curves against surface coverage in Fig. 4 of the main paper, we split coverage into ten bins of width 0.1. Within each stream, we average the relative IoU of the steps whose coverage falls in a bin; we then average each bin over the streams that reach it. A stream thus counts once per bin, however many of its steps fall there, so long streams do not dominate.

\begin{figure}[t]
    \centering
    \includegraphics[width=\linewidth]{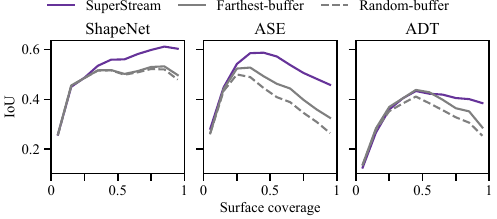}\par
    \vspace{-3.6pt}
    \caption{\textbf{Absolute IoU vs.\ surface coverage.} Fig. 4 with the IoU of each method, not divided by that of \fullcloud{}.}
    \label{fig:supp_coverage_absolute}
\end{figure}

\begin{figure}[ht!]
    \centering
    \includegraphics[width=\linewidth]{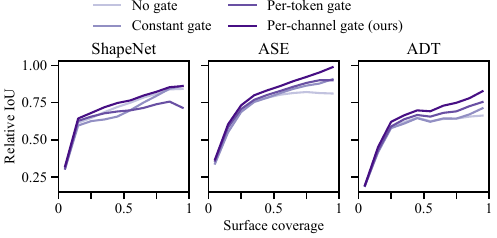}\par
    \vspace{-3.4pt}
    \caption{\textbf{State update: relative IoU vs.\ surface coverage.} Fig. 4 for \method{} with each way of merging the state of Tab. 4, on the same streams.}
    \label{fig:coverage_gating}
\end{figure}

\myparagraph{Absolute IoU.}
Fig.~\ref{fig:supp_coverage_absolute} shows Fig. 4 with the absolute IoU. On ASE and ADT it declines at high coverage for every method, and so does the IoU of \fullcloud{} (not plotted). The relative IoU factors this out, so the decline is a property of the objects, not a loss in aggregation.

\myparagraph{State-update variants.}
Fig.~\ref{fig:coverage_gating} shows the relative IoU of Fig. 4 for each way of merging the state of Tab. 4. On ASE, without a gate the relative IoU stalls at high coverage, while the per-channel gate keeps improving until the end of the stream: the gate is what lets the state keep integrating new views.

\begin{table*}[t]
    \captionsetup{type=table}
    \resizebox{\ifdim\width>\linewidth\linewidth\else\width\fi}{!}{%
\settowidth{\groupw}{\textbf{IoU} $\boldsymbol{\uparrow}$}
\begin{tabular}{l *{12}{w{c}{\groupw}}}
\toprule
\multirow{2}{*}{\textbf{Gate}}
& \multicolumn{4}{c}{\textbf{ASE}}
& \multicolumn{4}{c}{\textbf{ADT (GT)}}
& \multicolumn{4}{c}{\textbf{ADT (LingBot)}} \\
\cmidrule(lr){2-5}
\cmidrule(lr){6-9}
\cmidrule(lr){10-13}
& \textbf{IoU} $\boldsymbol{\uparrow}$ & \textbf{F1} $\boldsymbol{\uparrow}$ & \textbf{L1} $\boldsymbol{\downarrow}$ & \textbf{L2} $\boldsymbol{\downarrow}$
& \textbf{IoU} $\boldsymbol{\uparrow}$ & \textbf{F1} $\boldsymbol{\uparrow}$ & \textbf{L1} $\boldsymbol{\downarrow}$ & \textbf{L2} $\boldsymbol{\downarrow}$
& \textbf{IoU} $\boldsymbol{\uparrow}$ & \textbf{F1} $\boldsymbol{\uparrow}$ & \textbf{L1} $\boldsymbol{\downarrow}$ & \textbf{L2} $\boldsymbol{\downarrow}$ \\
\midrule
None
& 0.516 & 0.114 & 3.764 & 0.414
& 0.318 & 0.089 & 7.274 & 3.203
& 0.281 & 0.081 & 6.967 & 1.370 \\
Constant
& 0.558 & 0.127 & 3.306 & 0.241
& 0.344 & 0.096 & 5.681 & 1.113
& 0.300 & 0.087 & 6.530 & 1.228 \\
Per-token
& \cellcolor{secondbg}0.583 & \cellcolor{secondbg}0.146 & \cellcolor{secondbg}2.816 & \cellcolor{secondbg}0.170
& \cellcolor{secondbg}0.413 & \cellcolor{secondbg}0.114 & \cellcolor{secondbg}4.188 & \cellcolor{secondbg}0.631
& \cellcolor{secondbg}0.334 & \cellcolor{secondbg}0.100 & \cellcolor{secondbg}5.472 & \cellcolor{secondbg}0.919 \\
Per-channel (ours)
& \cellcolor{bestbg}0.629 & \cellcolor{bestbg}0.151 & \cellcolor{bestbg}2.744 & \cellcolor{bestbg}0.157
& \cellcolor{bestbg}0.427 & \cellcolor{bestbg}0.122 & \cellcolor{bestbg}4.124 & \cellcolor{bestbg}0.615
& \cellcolor{bestbg}0.351 & \cellcolor{bestbg}0.103 & \cellcolor{bestbg}5.251 & \cellcolor{bestbg}0.849 \\
\bottomrule
\end{tabular}%
}

    \vspace{-2.9pt}
    \caption{\textbf{Recurrent aggregator.} Final metrics of \method{} with each way of merging the state refined from a view into the carried one: the refined state replaces the carried one (no gate), or the two are mixed with one learned weight (constant gate) or with weights predicted from both states, one per token (per-token gate) or one per token and channel (per-channel gate, ours). L1 and L2 are $\times100$.}
    \label{tab:supp_gating}
\end{table*}

\begin{table*}[t]
    \captionsetup{type=table}
    \resizebox{\ifdim\width>\linewidth\linewidth\else\width\fi}{!}{%
\settowidth{\groupw}{\textbf{IoU} $\boldsymbol{\uparrow}$}
\begin{tabular}{l *{12}{w{c}{\groupw}}}
\toprule
\multirow{2}{*}{$\boldsymbol{T_{\max}}$\textbf{, }$\boldsymbol{K}$}
& \multicolumn{4}{c}{\textbf{ASE}}
& \multicolumn{4}{c}{\textbf{ADT (GT)}}
& \multicolumn{4}{c}{\textbf{ADT (LingBot)}} \\
\cmidrule(lr){2-5}
\cmidrule(lr){6-9}
\cmidrule(lr){10-13}
& \textbf{IoU} $\boldsymbol{\uparrow}$ & \textbf{F1} $\boldsymbol{\uparrow}$ & \textbf{L1} $\boldsymbol{\downarrow}$ & \textbf{L2} $\boldsymbol{\downarrow}$
& \textbf{IoU} $\boldsymbol{\uparrow}$ & \textbf{F1} $\boldsymbol{\uparrow}$ & \textbf{L1} $\boldsymbol{\downarrow}$ & \textbf{L2} $\boldsymbol{\downarrow}$
& \textbf{IoU} $\boldsymbol{\uparrow}$ & \textbf{F1} $\boldsymbol{\uparrow}$ & \textbf{L1} $\boldsymbol{\downarrow}$ & \textbf{L2} $\boldsymbol{\downarrow}$ \\
\midrule
20, 5
& 0.607 & 0.139 & 2.868 & 0.165
& 0.387 & 0.087 & 11.361 & 12.588
& 0.347 & 0.097 & 5.352 & 0.858 \\
50, 5
& \cellcolor{secondbg}0.626 & \cellcolor{bestbg}0.153 & \cellcolor{bestbg}2.738 & \cellcolor{bestbg}0.156
& 0.421 & \cellcolor{secondbg}0.124 & \cellcolor{secondbg}4.157 & \cellcolor{secondbg}0.625
& \cellcolor{secondbg}0.352 & \cellcolor{bestbg}0.104 & \cellcolor{secondbg}5.247 & \cellcolor{secondbg}0.849 \\
100, 5 (ours)
& \cellcolor{bestbg}0.629 & \cellcolor{secondbg}0.151 & \cellcolor{secondbg}2.744 & \cellcolor{secondbg}0.157
& \cellcolor{bestbg}0.427 & 0.122 & \cellcolor{bestbg}4.124 & \cellcolor{bestbg}0.615
& 0.351 & \cellcolor{secondbg}0.103 & 5.251 & \cellcolor{secondbg}0.849 \\
100, 10
& 0.625 & 0.147 & 2.787 & 0.163
& \cellcolor{secondbg}0.423 & 0.117 & 4.204 & 0.635
& \cellcolor{bestbg}0.354 & \cellcolor{secondbg}0.103 & \cellcolor{bestbg}5.167 & \cellcolor{bestbg}0.821 \\
100, 20
& 0.614 & 0.142 & 2.852 & 0.172
& 0.414 & \cellcolor{bestbg}0.130 & 4.294 & 0.676
& 0.342 & \cellcolor{secondbg}0.103 & 5.324 & 0.857 \\
\bottomrule
\end{tabular}%
}

    \vspace{-2.9pt}
    \caption{\textbf{Training horizon and gradient truncation.} Final metrics of \method{} trained with windows of up to $T_{\max}$ views and gradients through the last $K$ steps, each varied alone from our configuration ($T_{\max}=100$, $K=5$). L1 and L2 are $\times100$.}
    \label{tab:supp_tmax_k}
\end{table*}

\section{Extended Tables}
\label{sec:supp_tables}

Tab.~\ref{tab:supp_gating} and Tab.~\ref{tab:supp_tmax_k} extend Tab. 4 in the main
by reporting report IoU, F1, L1 and L2.

\myparagraph{Recurrent aggregator.}
Tab.~\ref{tab:supp_gating} confirms that per-channel gating performs best across all four metrics in every setting. The gains therefore extend beyond volumetric overlap to surface reconstruction quality. Per-token gating consistently ranks second, supporting adaptive updates within each token rather than a single blending weight for the entire state.

\myparagraph{Training horizon and gradient truncation.}
Tab.~\ref{tab:supp_tmax_k} shows that our configuration ($T_{\max}=100$, $K=5$) provides consistently strong performance, although no configuration dominates every metric. Short windows ($T_{\max}=20$) notably increase Chamfer errors on ADT with ground-truth poses. Extending gradient propagation offers mixed benefits: $K=10$ slightly improves results with LingBot-Map poses, while $K=20$ increases F1 on ADT with ground-truth poses but lowers IoU and worsens Chamfer distances. These results favor long observation histories with short gradient horizons as an effective overall trade-off.

\section{Additional Implementation Details}
\label{sec:supp_details}

\begin{figure*}[!t]
    \includegraphics[width=\textwidth]{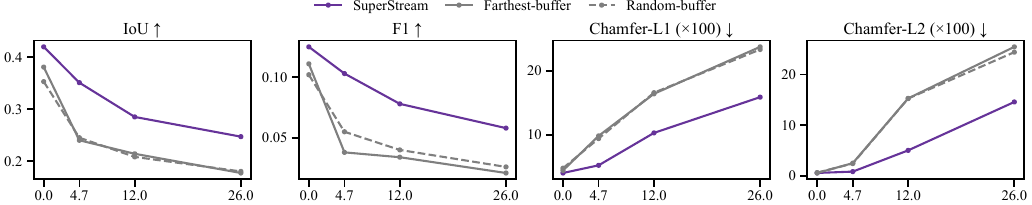}\par
    \vspace{-3.6pt}
    \caption{\textbf{Robustness to camera ATE on ADT, all metrics.} Fig. 6 with every metric: IoU, F1, L1, and L2 for \method{}, \farthestbuffer{}, and \randombuffer{} from Tab. 2. Camera sources are ground truth (0\,cm), LingBot-Map (4.7\,cm), DPVO (12.0\,cm), and StreamVGGT (26.0\,cm). L1 and L2 are $\times100$.}
    \label{fig:supp_camera_error}
\end{figure*}

\myparagraph{Stream initialization.}
Normalizing a small initial patch can excessively magnify the remaining object geometry. At test time, reconstruction therefore starts at the first view containing at least 1,024 points, skipping earlier observations. Training windows may start at any view containing at least two points.

\myparagraph{Trackers and evaluation.}
We run all trackers with default settings except the input rates and LingBot-Map's fixed keyframe interval. LingBot-Map processes 518\,px frames at 10\,Hz, poses its first 8 frames (the scale frames) together, attends to a 64-frame KV window, and appends every third frame to its cache (a keyframe). DPVO runs at 15\,Hz without loop closure, and StreamVGGT at 1\,Hz in bf16. Reconstruction uses LingBot-Map keyframes (approximately 3.4\,Hz: every third frame at 10\,Hz, plus the 8 scale frames), confirmed DPVO keyframes (approximately 2\,Hz), and every processed StreamVGGT frame (1\,Hz). 

Fig.~\ref{fig:supp_camera_error} extends Fig.~6 of the main paper by adding F1 and Chamfer-L2 to the IoU and Chamfer-L1 results. Across all four metrics, \method{} outperforms both buffer baselines under every camera source. The ground-truth-pose reference uses every ninth frame (approximately 3.3\,Hz), whereas Tab.~1 of the main paper uses every frame.

We express observations in the tracker frame, converting to metres using the scale from an offline Sim(3) alignment to the ground-truth trajectory. We align the initial gravity direction with the vertical axis while preserving heading and origin. For evaluation, we translate the ground-truth object by the mean displacement of its observed points under estimated versus ground-truth poses. This prediction-independent correction is shared across methods and leaves relative misregistration and rotational errors uncorrected.

\end{document}